\documentclass[10pt,twocolumn,letterpaper]{article}
\usepackage[pagenumbers]{cvpr} % To force page numbers, e.g. for an arXiv version

\usepackage{booktabs}
\usepackage{colortbl}
\usepackage{amsfonts}
\usepackage{multirow}
\usepackage{graphicx}
\usepackage{amsmath}
\usepackage{upgreek}
\usepackage{nicefrac}
\usepackage{microtype}
\usepackage{xspace}
\usepackage{caption}
\usepackage{float}
\usepackage{pifont}
\newcommand{\cmark}{\ding{51}}
\newcommand{\xmark}{\ding{55}}

\definecolor{cvprblue}{rgb}{0.21,0.49,0.74}
\usepackage[pagebackref,breaklinks,colorlinks,allcolors=cvprblue]{hyperref}

\def\confName{CVPR}
\def\confYear{2027}

\title{Geometry-Aware Neural Rendering for High-Resolution Novel View Synthesis}

\author{
    Jialiang Wang$^{1}$\footnotemark[1]\quad
	Runmin Zhang$^{1}$\footnotemark[1]\quad
    Wuhao Tan$^{2}$\quad
    Zhu Yu$^{1}$\quad
    Qi Zhang$^{2}$\\
    Ying Feng$^{2}$\quad
    Si-Yuan Cao$^{1}$\quad
    Huaqi Zhang$^{2}$\quad
    Hui-Liang Shen$^{1}$\footnotemark[2]\\
	{\small $^{1}$Zhejiang University}\quad
	{\small $^{2}$vivo Mobile Communication Co., Ltd.}\\
}

\begin{document}
\maketitle

\begingroup
    \renewcommand{\thefootnote}{\fnsymbol{footnote}}
    \footnotetext[1]{Equal contribution.}
    \footnotetext[2]{Corresponding author.}
\endgroup
\setcounter{footnote}{0}

\begin{abstract}
High-resolution feed-forward 3D Gaussian Splatting (3DGS) remains constrained by costly geometric reconstruction and difficulty preserving fine appearance details. Rendering refiners can improve visual quality but may produce source-inconsistent details when cross-view correspondences are learned implicitly. We present \textbf{GeoSharp}, a geometry-aware neural rendering framework that \textbf{uses reliable coarse geometry to guide high-resolution appearance reconstruction} at both the primitive and image levels. Specifically, we construct point-wise neural Gaussian primitives on shared 3D points recovered from low-resolution geometry, encoding high-resolution source appearance in compact features for lightweight image-space decoding. A geometry-aware refinement network then uses Gaussian-derived correspondences and deformable source feature aggregation to recover source-consistent details in a single forward pass. Extensive experiments on three benchmarks demonstrate that GeoSharp achieves state-of-the-art performance in 2K novel view synthesis, while maintaining high rendering and refinement efficiency.
\end{abstract}

\begin{figure}[!t]
  \centering
  \includegraphics[width=\columnwidth]{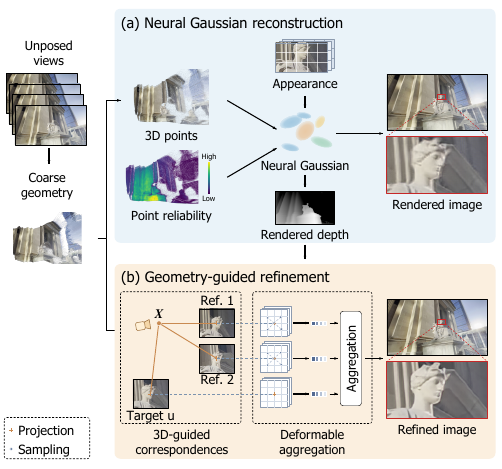}
  \vspace{-6mm}
  \caption{\textbf{Overview of GeoSharp.} GeoSharp leverages shared coarse geometry to guide high-resolution rendering at both the primitive and image levels. (a) We construct point-wise neural Gaussian primitives on 3D points, using geometric reliability to guide primitive prediction and encoding high-resolution source appearance in compact neural features for rendering. (b) Gaussian-rendered depth establishes target-to-source correspondences, guiding deformable reference feature aggregation to recover source-consistent details while accommodating geometric misalignment.}
  \label{fig:teaser}
  \vspace{-6mm}
\end{figure}

\section{Introduction}

Feed-forward 3D Gaussian Splatting (3DGS)~\cite{charatan2024pixelsplat, chen2024mvsplat, jiang2025anysplat, liu2026worldmirror} enables efficient novel view synthesis by directly predicting renderable scene representations without per-scene optimization. However, extending these methods to high-resolution rendering (\eg, 2K resolution) remains challenging. Existing 3D reconstruction foundation models~\cite{wang2025vggt, wang2026vggtomega} may not generalize reliably beyond their training resolutions (\eg, 512 resolution), while pixel-aligned Gaussian prediction further increases primitive counts and rendering costs.

LGTM~\cite{lao2026lgtm} addresses this computational burden through textured Gaussians, pairing compact geometric primitives with rich per-primitive textures. Nevertheless, its pixel-aligned parameterization can introduce redundant primitives across overlapping input views, while explicit textures alone may not fully capture fine-grained appearance. This motivates complementing compact geometry with learned image-space appearance decoding.

Even with richer appearance representations, missing details and rendering artifacts can persist. Rendering refiners~\cite{wu2025difix3d, wang2026dualdiff3d} address these imperfections through image generation priors and reference-view conditioning. However, when reference information is incorporated through global attention, source-target correspondences are learned implicitly, making fine-grained texture transfer ambiguous. The resulting details may be perceptually plausible yet inconsistent with source observations, highlighting the need for explicit geometric guidance during detail recovery.

Motivated by these observations, we present \textbf{GeoSharp}, a geometry-aware neural rendering framework comprising point-wise neural Gaussian primitives and geometry-aware detail recovery, as shown in Fig.~\ref{fig:teaser}. Our key idea is that \textbf{reliable coarse geometry can support high-resolution appearance reconstruction at both the primitive and image levels}. GeoSharp leverages this shared geometry to construct neural Gaussian primitives and to establish cross-view correspondences for subsequent detail recovery.

Specifically, we construct \textbf{point-wise neural Gaussian primitives} by consolidating low-resolution geometry predicted by a pretrained geometry foundation model~\cite{wang2026vggtomega} into a shared 3D point set. In this process, depth confidence and multi-view consistency checking provide reliability features that condition primitive prediction and help suppress geometry-induced artifacts such as floaters. For appearance modeling, each primitive is equipped with low-dimensional neural features encoding high-resolution source appearance. These features are rasterized alongside colors and jointly decoded by a lightweight image-space network to reconstruct detailed appearance.

Building upon these neural renderings, we further introduce \textbf{geometry-aware detail recovery}, a refinement network that directly predicts high-quality images from imperfect renderings. Specifically, Gaussian-rendered depth and camera parameters establish target-to-source correspondences, directing feature aggregation toward relevant source regions. Deformable attention adaptively adjusts sampling around these coarse projections to accommodate residual geometric misalignment. Furthermore, we fuse semantic features with high-resolution texture features to produce fine details in the rendered images.

By combining the point-wise neural Gaussian primitives and geometry-aware detail recovery, GeoSharp achieves state-of-the-art performance in 2K novel view synthesis on DL3DV-140~\cite{ling2024dl3dv}, ScanNet++~\cite{yeshwanth2023scannetpp}, and Mip-NeRF 360~\cite{barron2022mipnerf360}. With 4 input views, our neural renderer improves LPIPS by 0.059 over LGTM~\cite{lao2026lgtm}, while our refined outputs outperform DIFIX~\cite{wu2025difix3d} by 0.033. Moreover, the renderer achieves 100 FPS, while the refiner reduces inference time by approximately 80\% compared with DIFIX~\cite{wu2025difix3d}, supporting real-time neural rendering and interactive high-resolution detail recovery. Our contributions are summarized as follows:

\begin{itemize}
\item We propose \textbf{GeoSharp}, a geometry-aware neural rendering framework that uses reliable coarse geometry to guide high-resolution appearance reconstruction at both the primitive and image levels.
\item We introduce \textbf{point-wise neural Gaussian primitives} that encode high-resolution source appearance in compact features on shared 3D points, enabling detailed rendering through lightweight image-space decoding.
\item We develop \textbf{geometry-aware detail recovery} that uses Gaussian-derived correspondences to guide adaptive source feature aggregation, recovering source-consistent details while accommodating geometric misalignment.
\item Extensive experiments on three benchmarks demonstrate state-of-the-art novel view synthesis at 2K resolution, with real-time neural rendering and efficient refinement.
\end{itemize}

\begin{figure*}[t]
  \centering
  \includegraphics[width=\textwidth]{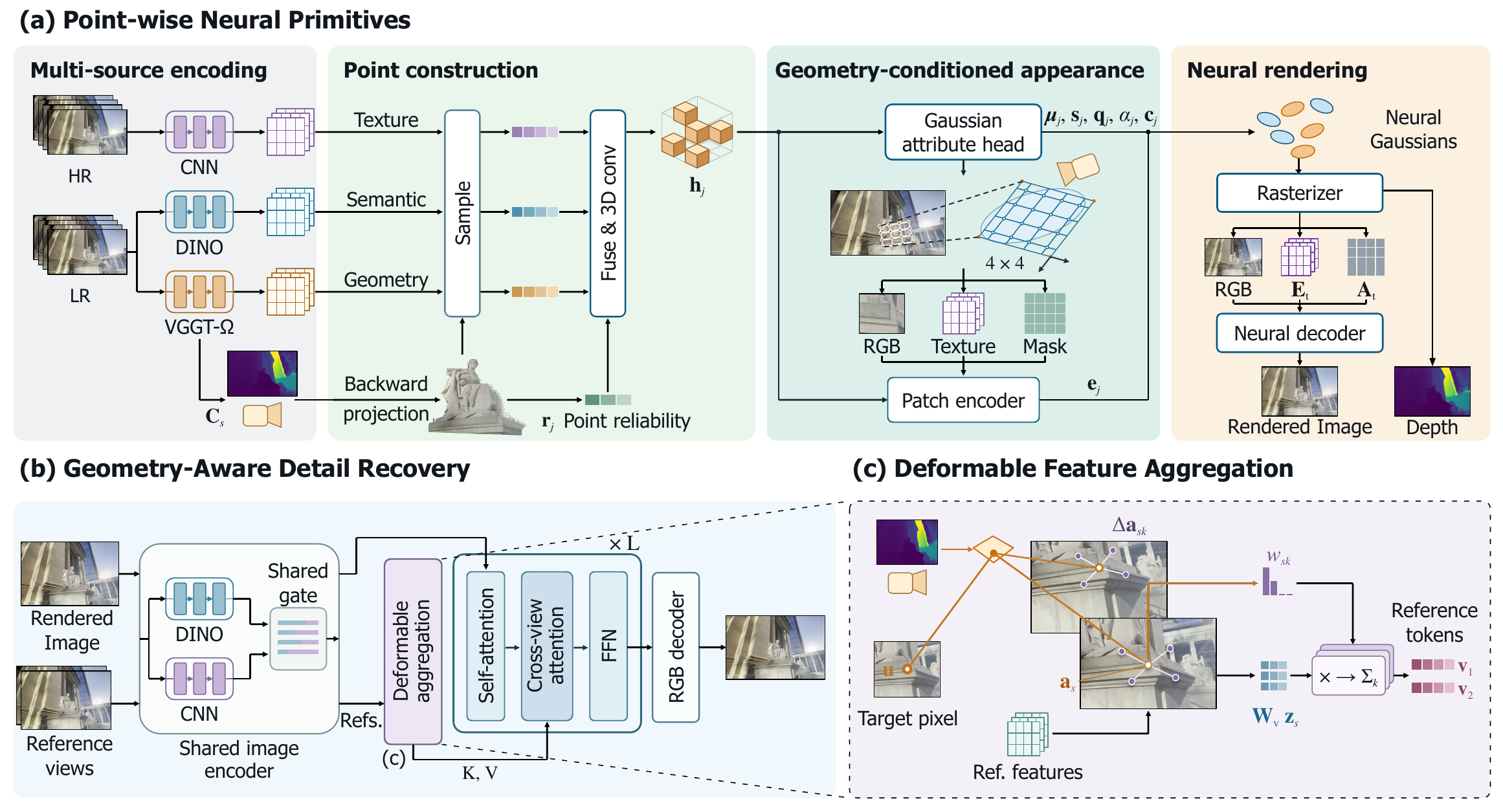}
  \caption{\textbf{Schematics and detailed architectures of GeoSharp.} (a) We construct point-wise neural Gaussian primitives from unposed images, using point reliability to guide attribute prediction and encoding high-resolution source appearance in compact features for neural rendering. (b) Gaussian-rendered depth establishes target-to-source correspondences for reference-guided detail recovery. (c) Deformable sampling around geometric projections gathers local reference features while accommodating residual misalignment.}
  \vspace{-4mm}
  \label{fig:method_overview}
\end{figure*}

\section{Related Works}

\noindent\textbf{Feed-Forward Novel View Synthesis.} Neural Radiance Fields (NeRF)~\cite{mildenhall2021nerf} and 3D Gaussian Splatting (3DGS)~\cite{kerbl2023gaussians} represent scenes using implicit radiance fields and explicit Gaussian primitives, respectively, although their original formulations rely on per-scene optimization. Early generalizable volumetric rendering approaches~\cite{yu2021pixelnerf, wang2021ibrnet} condition radiance fields on source-view image features, while transformer-based methods~\cite{jin2024lvsm, jia2026efficient} explore direct novel-view prediction with reduced reliance on explicit 3D representations. In parallel, feed-forward 3DGS approaches~\cite{charatan2024pixelsplat, chen2024mvsplat, zhang2024gs, xu2025depthsplat, he2026surfsplat, he2026compactsplat} directly predict 3D Gaussian representations for efficient rasterization, although most of them assume known camera poses for the input views. Recent advances in 3D reconstruction foundation models~\cite{wang2024dust3r, wang2025vggt, wang2026pi, lin2025da3, wang2026vggtomega, yu2026towards, fang2026dens3r, gao2026more, yu2026large, fang2026more4d, zou2026iggt4d} have further enabled approaches~\cite{jiang2025anysplat, liu2026worldmirror, ye2025no, ye2026yonosplat, zhang2026splatflux, sun2026uni3r, chen2024pref3r} to jointly estimate scene geometry and camera parameters from uncalibrated images. Building on these advances, 3D volume- and token-based representations~\cite{miao2025evolsplat, ye2026anchor3dgs, an2026c3g, ren2026tokengs, li2026querysplat} reduce the redundancy of pixel-aligned Gaussian primitives by predicting scene representations in shared 3D spaces. Despite this progress, many existing methods are still primarily designed and evaluated at relatively low input resolutions (e.g., 256-512 pixels), limiting their applicability to real-world scenarios that require high-resolution novel-view synthesis. LGTM~\cite{lao2026lgtm} improves the resolution scalability of feed-forward 3DGS by combining compact Gaussians predicted from low-resolution inputs with high-resolution textures. However, its pixel-aligned design introduces redundancy across views, while texture-based modeling may still limit the flexibility of fine-grained appearance modeling.

\noindent\textbf{Appearance Representations for Gaussian Splatting.} 3DGS and 2DGS~\cite{kerbl2023gaussians, huang20242d} represent appearance using spherical harmonics (SH), offering limited capacity for high-frequency textures. Recent methods enhance appearance modeling with per-Gaussian textures~\cite{chao2025textured,lao2026lgtm} or shared neural texture representations~\cite{zhang2025neural, wang2025neural}. Alternatively, neural feature-based methods encode appearance into neural features and decode them into images using neural networks~\cite{rakhimov2022npbgpp, wewer2024latentsplat}. Unlike prior feature-based methods, our GeoSharp introduces reliability-aware point-wise neural Gaussian primitives, anchoring high-resolution appearance features to shared 3D points for feed-forward 2K novel-view synthesis.

\noindent\textbf{Reference-Guided Rendering Refinement.} Rendered images often suffer from blurry details and artifacts, motivating post-rendering refinement with reference views. Early methods~\cite{zhou2023nerflix, bosiger2024mariner} exploit cross-view feature aggregation and explicit matching to transfer details from nearby views. Recent approaches~\cite{wu2025difix3d, wu2025genfusion, fischer2025flowr, yin2025gsfixer, vuong2026fixanything, dong2026one, wang2026dualdiff3d, cao2026geoquery} further leverage generative priors for image or video refinement. DIFIX~\cite{wu2025difix3d} adopts reference-conditioned one-step diffusion, while DualDiff~\cite{wang2026dualdiff3d} decouples structural and appearance information. GeoQuery~\cite{cao2026geoquery} relies on external metric-depth estimators~\cite{lin2025da3, fu2024mvsformer++} for localized reference aggregation. In contrast, our GeoSharp directly uses Gaussian-rendered depth and camera parameters for correspondence estimation, avoiding additional depth estimators, while deformable aggregation compensates for residual geometric misalignment.

\section{Method}
\label{sec:method}

\subsection{Overview}
\label{sec:overview}
Given $\mathrm{N}$ unposed source images $\{\mathbf{I}_{s}\}_{s=1}^{\mathrm{N}}$, where $\mathbf{I}_{s}\in\mathbb R^{\mathrm{H}\times\mathrm{W}\times3}$, our goal is to reconstruct a scene and synthesize a high-resolution image at a target camera $\mathbf{C}_{\mathrm{t}}$. Here, $\mathrm{H}$ and $\mathrm{W}$ denote the image height and width, and $\mathbf{C}$ comprises camera intrinsics and extrinsics. As illustrated in Figs.~\ref{fig:teaser} and~\ref{fig:method_overview}, GeoSharp comprises neural Gaussian reconstruction and rendering, followed by geometry-aware detail recovery.

The reconstruction network $\mathcal F_{\mathrm{rec}}$ estimates source cameras and a shared set of neural Gaussian primitives:
\begin{equation}
\bigl(\mathcal G,\{\mathbf{C}_{s}\}_{s=1}^{\mathrm{N}}\bigr)
=\mathcal F_{\mathrm{rec}}\bigl(\{\mathbf{I}_{s}\}_{s=1}^{\mathrm{N}}\bigr).
\label{eq:overview_reconstruction}
\end{equation}
Geometry is estimated from low-resolution inputs and consolidated into shared 3D points. Reliability cues guide Gaussian attribute prediction, while source appearance at the original resolution is encoded into compact per-primitive features (Sec.~\ref{sec:primitives}). For a target camera $\mathbf{C}_{\mathrm{t}}$, Gaussian rasterization $\mathcal S$ and an image-space decoder $\uppsi$ produce the neural Gaussian rendering as follows:
\begin{equation}
\begin{aligned}
(\mathbf{B}_{\mathrm{t}},\mathbf{E}_{\mathrm{t}},\mathbf{A}_{\mathrm{t}},\mathbf{D}_{\mathrm{t}})
&=\mathcal S(\mathcal G,\mathbf{C}_{\mathrm{t}}),\\
\widetilde{\mathbf{I}}_{\mathrm{t}}
&=\mathbf{B}_{\mathrm{t}}+\uppsi([\mathbf{B}_{\mathrm{t}},\mathbf{E}_{\mathrm{t}},\mathbf{A}_{\mathrm{t}}]).
\end{aligned}
\label{eq:overview_rendering}
\end{equation}
$\mathbf{B}_{\mathrm{t}}$, $\mathbf{E}_{\mathrm{t}}$, $\mathbf{A}_{\mathrm{t}}$, and $\mathbf{D}_{\mathrm{t}}$ denote rasterized RGB, neural features, accumulated opacity, and depth, respectively. The decoder $\uppsi$ predicts an RGB residual to recover fine appearance details.

Finally, the refinement network $\mathcal F_{\mathrm{ref}}$ predicts
\begin{equation}
\widehat{\mathbf{I}}_{\mathrm{t}}=\mathcal F_{\mathrm{ref}}\!\left(
\widetilde{\mathbf{I}}_{\mathrm{t}},\mathbf{D}_{\mathrm{t}},\mathbf{C}_{\mathrm{t}},
\{(\mathbf{I}_{s},\mathbf{C}_{s})\}_{s\in\mathcal R_{\mathrm{t}}}\right),
\label{eq:overview_refinement}
\end{equation}
where $\mathcal R_{\mathrm{t}}$ indexes source reference views. In the refinement process, the Gaussian-rendered depth and cameras establish target-to-source correspondences for deformable reference feature aggregation (Sec.~\ref{sec:recovery}). The network directly regresses $\widehat{\mathbf{I}}_{\mathrm{t}}$, producing a high-resolution image with rich visual details in a single forward pass.

\subsection{Point-Wise Neural Gaussian Primitives}
\label{sec:primitives}
We reconstruct a shared set of 3D Gaussian primitives and attach compact neural features to encode high-resolution source appearance. We denote the scene representation as
\begin{equation}
\mathcal G=\{g_j=(\boldsymbol\mu_j,\mathbf s_j,\mathbf q_j,\alpha_j,\mathbf c_j,\mathbf e_j)\}_{j=1}^{\mathrm{M}},
\label{eq:primitives}
\end{equation}
where $\boldsymbol\mu_j\in\mathbb R^3$, $\mathbf s_j\in\mathbb R^3$, $\mathbf q_j\in\mathbb R^4$, $\alpha_j$, and $\mathbf c_j\in\mathbb R^3$ denote the center, scale, rotation, opacity, and base RGB color, respectively. The neural feature $\mathbf e_j\in\mathbb R^{16}$ encodes local appearance for image-space decoding. As shown in Fig.~\ref{fig:method_overview}(a), we first construct shared points from coarse geometry, then predict Gaussian attributes using point reliability, and finally encode and render their high-resolution appearance.

\noindent\textbf{Point Construction.}
We estimate geometry at low resolution while retaining the original images for appearance modeling. Each source image is resized to $\mathrm{H}_{\mathrm{LR}}\times\mathrm{W}_{\mathrm{LR}}$, approximately preserving its aspect ratio under a pixel budget of $512^2$. VGGT-$\Omega$~\cite{wang2026vggtomega} predicts source cameras $\mathbf C_s$, depths $\mathbf D_s\in\mathbb R^{\mathrm{H}_{\mathrm{LR}}\times\mathrm{W}_{\mathrm{LR}}}$, and depth confidence. We back-project these depths into a common 3D coordinate system, and merge overlapping observations through voxel-based point selection. Each occupied voxel retains the point nearest to its observing camera, yielding a shared point $\mathbf p_j$. We preserve its source-view index $s(j)$ and source pixel $\mathbf u_j$, allowing each point to retrieve appearance from its own source observation.

\noindent\textbf{Reliability-Aware Gaussian Prediction.}
Coarse depth errors can produce inconsistent points and floaters. We therefore describe each point using both source depth confidence and multi-view depth agreement, and use these reliability cues to condition Gaussian prediction. A point is projected into the other source views and its projected depth is compared with the corresponding depth maps. Invalid projections and views in which the point lies behind a nearer surface beyond the depth tolerance are excluded. Among the remaining views, depth agreement counts as support and disagreement as conflict. Let $\kappa_j$ denote source depth confidence, $n_j^{\mathrm{sup}}$ the support count including the source view, and $m_j$ the conflict count. The reliability vector is defined as
\begin{equation}
\begin{aligned}
\mathbf r_j&=\left[
\frac{\kappa_j}{1+\kappa_j}\frac{n_j^{\mathrm{sup}}}{\mathrm N}\exp(-m_j),\;
\frac{n_j^{\mathrm{sup}}}{\mathrm N},\;b_j\right],\\
b_j&=\mathbf 1\{n_j^{\mathrm{sup}}\geq\min(2,\mathrm N),\;m_j\leq1\}.
\end{aligned}
\label{eq:reliability}
\end{equation}
Its components encode confidence-weighted agreement, the support ratio, and a binary reliability indicator. Together, they describe uncertainty within an observation and consistency across views.

\begin{figure}[t]
    \centering
    \captionsetup{skip=2pt}
    \includegraphics[width=\columnwidth]{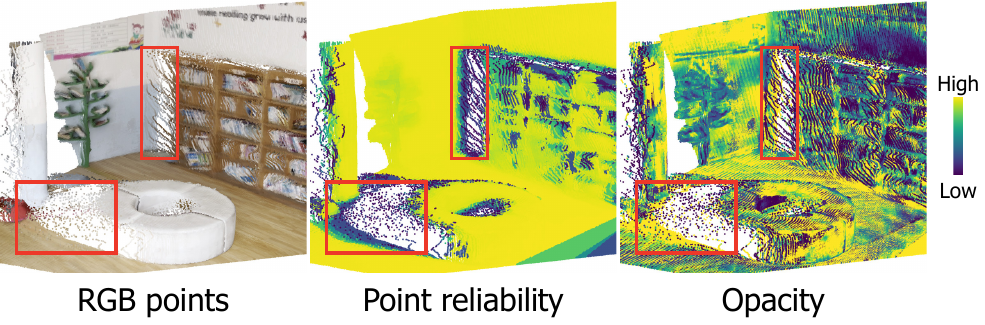}
    \caption{\textbf{Visualization of the point reliability.} Floating points exhibit low reliability and low predicted opacity, reducing their contribution to rendering.}
    \vspace{-2mm}
    \label{fig:geometric_reliability}
\end{figure}

For each point $\mathbf p_j$, we construct its initial representation by combining the reliability feature $\mathbf r_j$ with geometry features $\mathbf F_{s(j)}^{\mathrm{geo}}$ from VGGT-$\Omega$~\cite{wang2026vggtomega}, semantic features $\mathbf F_{s(j)}^{\mathrm{sem}}$ from DINOv3~\cite{simeoni2025dinov3}, and CNN appearance features $\mathbf F_{s(j)}^{\mathrm{app}}$ from its associated source view. The geometry and semantic features are extracted from LR images, while the CNN encodes high-resolution appearance. We then apply 3D convolutions to aggregate spatial context among neighboring points, yielding the point feature $\mathbf h_j$. Finally, a Gaussian head decodes $\mathbf h_j$ into Gaussian attributes. Fig.~\ref{fig:geometric_reliability} shows that geometric reliability highlights floating points, whose Gaussians receive low opacity and thus contribute less to rendering.

\begin{figure}[!t]
  \centering
  \captionsetup{skip=2pt}
  \includegraphics[width=\columnwidth]{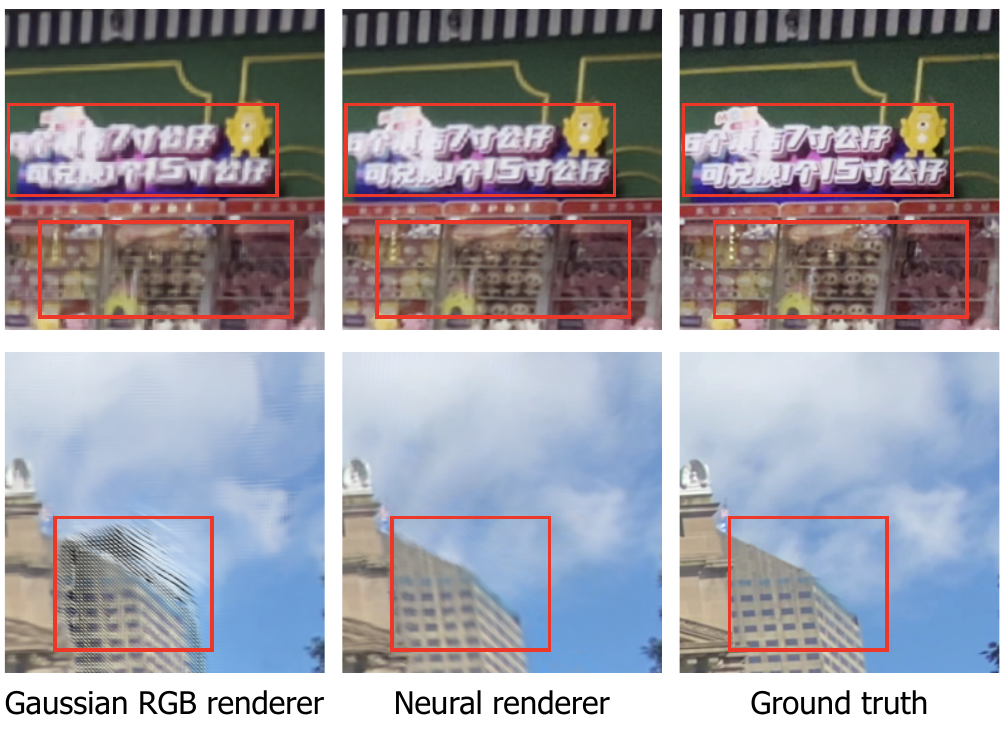}
  \caption{\textbf{Effect of neural rendering.} Compared with Gaussian RGB rendering, our neural renderer produces clearer details and finer textures in the highlighted regions.}
  \vspace{-2mm}
  \label{fig:neural_appearance}
\end{figure}

\noindent\textbf{Neural Appearance Encoding.}
To preserve fine source texture, we encode a compact appearance feature $\mathbf e_j$ for each Gaussian. Using the predicted Gaussian geometry, we construct a local $4\times4$ planar grid and project it into the associated source view:
\begin{equation}
\mathbf x_j(\xi,\eta)=\uppi_{\mathbf C_{s(j)}}\!\left(
\boldsymbol\mu_j+\mathbf R(\mathbf q_j)[s_{j1}\xi,\,s_{j2}\eta,\,0]^{\top}\right),
\label{eq:appearance_grid}
\end{equation}
where $\mathbf R(\mathbf q_j)$ is the rotation matrix corresponding to $\mathbf q_j$, $\xi$ and $\eta$ index the normalized grid positions, and $\uppi_{\mathbf C}$ denotes projection into camera $\mathbf C$. At the projected locations, we gather source RGB and CNN appearance features to form a local patch, which is encoded together with the point feature $\mathbf h_j$:
\begin{equation}
\begin{aligned}
\mathbf P_j&=[\mathbf I_{s(j)}[\mathbf x_j],\,\mathbf F_{s(j)}^{\mathrm{app}}[\mathbf x_j],\,\mathbf V_j],\\
\mathbf e_j&=\upphi(\mathbf P_j,\mathbf h_j).
\end{aligned}
\label{eq:appearance_encoding}
\end{equation}
Here, $\mathbf V_j$ marks valid projections. The patch encoder $\upphi$ aggregates these local appearance cues with $\mathbf h_j$ into the 16-dimensional $\mathbf e_j$, encoding source texture aligned with the Gaussian geometry.

\noindent\textbf{Neural Rendering.}
Following Eq.~\ref{eq:overview_rendering}, we first rasterize the neural Gaussian primitives and then decode the rasterized outputs with the decoder $\uppsi$. As shown in Fig.~\ref{fig:neural_appearance}, our neural renderer produces clearer details and finer textures than Gaussian RGB rendering.

\begin{figure}[!t]
  \centering
  \captionsetup{skip=2pt}
  \includegraphics[width=\columnwidth]{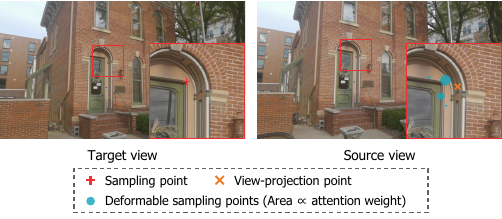}
  \caption{\textbf{Visualization of deformable feature aggregation.} Deformable sampling locations adapt around geometric projections to gather relevant source features and accommodate residual misalignment. Circle area indicates attention weight.}
  \label{fig:attention_confidence}
\end{figure}

\subsection{Geometry-Aware Detail Recovery}
\label{sec:recovery}
To recover fine details missing from the target rendering, we aggregate appearance from geometrically corresponding regions in the source images. As shown in Fig.~\ref{fig:method_overview}(b), we encode the rendered and source images, use Gaussian-derived correspondences to guide adaptive source feature sampling, and fuse the aggregated features into the target representation to reconstruct the refined image.

\noindent\textbf{Image Feature Encoding.}
We extract DINOv3 semantic features and CNN appearance features from the rendered and source images. A learned channel-wise gate combines semantic context and local texture into image features $\mathbf z_i$, where $i\in\{\mathrm t\}\cup\mathcal R_{\mathrm t}$.

\noindent\textbf{Geometry-Guided Reference Aggregation.}
For each target location $\mathbf u$, Gaussian-rendered depth and camera parameters identify its corresponding location in source view $s$:
\begin{equation}
\mathbf a_s(\mathbf u)=\uppi_{\mathbf C_s}\!\left(
\uppi_{\mathbf C_{\mathrm t}}^{-1}(\mathbf u,\mathbf D_{\mathrm t}[\mathbf u])\right),
\quad s\in\mathcal R_{\mathrm t},
\label{eq:correspondence}
\end{equation}
where $\uppi_{\mathbf C_{\mathrm t}}^{-1}$ back-projects $\mathbf u$ into 3D using $\mathbf D_{\mathrm t}[\mathbf u]$, and $\uppi_{\mathbf C_s}$ projects the resulting point into source view $s$. Since the reconstructed geometry may be imperfect, we treat $\mathbf a_s(\mathbf u)$ as a coarse anchor and learn where to sample around it, as illustrated in Fig.~\ref{fig:method_overview}(c). The source feature at each anchor predicts $\mathrm K$ offsets $\Delta\mathbf a_{sk}(\mathbf u)$ and normalized sampling weights $w_{sk}(\mathbf u)$. We aggregate the sampled features to obtain source appearance associated with target location $\mathbf u$:
\begin{equation}
\mathbf v_s(\mathbf u)=\sum_{k=1}^{\mathrm K}w_{sk}(\mathbf u)\,
\mathbf W_{\mathrm v}\mathbf z_s\!\left(\mathbf a_s(\mathbf u)+\Delta\mathbf a_{sk}(\mathbf u)\right),
\label{eq:deformable_aggregation}
\end{equation}
where $\mathbf W_{\mathrm v}$ projects the sampled features. The learned offsets compensate for residual geometric misalignment when gathering source details. Geometric anchors reduce ambiguity when similar textures appear at different source locations, directing feature retrieval toward the scene region corresponding to each target token. Fig.~\ref{fig:attention_confidence} visualizes how the sampling locations adapt around the projected anchors to retrieve relevant source features.

\noindent\textbf{Reference Fusion and Image Decoding.}
We fuse source appearance into the target representation using stacked transformer blocks, each consisting of self-attention, cross-attention, and a feed-forward network (FFN). Within each block, self-attention first aggregates information across all tokens in the target image, enriching local target features with context from the entire image. Cross-attention then enhances each target token at $\mathbf u$ with its geometrically corresponding source features $\{\mathbf v_s(\mathbf u)\}_{s\in\mathcal R_{\mathrm t}}$. This associates the appearance information used for enhancement with the scene region depicted at that target location. After the stacked blocks, an RGB decoder reconstructs the entire refined image $\widehat{\mathbf I}_{\mathrm t}$ from the enhanced target features.

\begin{table*}[!t]
    \centering
    \caption{\textbf{Quantitative comparison of novel view synthesis on the DL3DV-140~\cite{ling2024dl3dv} benchmark.} Gaussian rendering and reference-guided refinement are evaluated separately, and the \textbf{best} and \underline{second-best} results are highlighted for clarity. The rendering and refinement times are measured on an RTX 4090 GPU using images at a resolution of $2048\times1152$.}
    \label{tab:cmp_dl3dv}
    \resizebox{\textwidth}{!}{
        \renewcommand{\tabcolsep}{4pt}{}
        \renewcommand{\arraystretch}{1.1}
        \begin{tabular}{lcccccccccc}
            \toprule
            \multirow{2}{*}{\textbf{Method}} &
            \multicolumn{3}{c}{\textbf{2 Views}} &
            \multicolumn{3}{c}{\textbf{4 Views}} &
            \multicolumn{3}{c}{\textbf{6 Views}} &
            \multirow{2}{*}{\textbf{Time (ms)} $\downarrow$} \\
            \cmidrule(lr){2-4} \cmidrule(lr){5-7} \cmidrule(lr){8-10}
            & PSNR $\uparrow$ & SSIM $\uparrow$ & LPIPS $\downarrow$
            & PSNR $\uparrow$ & SSIM $\uparrow$ & LPIPS $\downarrow$
            & PSNR $\uparrow$ & SSIM $\uparrow$ & LPIPS $\downarrow$
            & \\
            \midrule
            \multicolumn{11}{@{}l@{}}{\textit{Gaussian rendering}} \\
            AnySplat~\cite{jiang2025anysplat} & 21.43 & 0.662 & 0.441 & 20.29 & 0.642 & 0.476 & 19.52 & 0.627 & 0.494 & \underline{4.40} \\
            DA3~\cite{lin2025da3} & 23.58 & 0.746 & 0.387 & \underline{22.59} & 0.726 & 0.406 & \underline{22.06} & 0.715 & 0.416 & 4.43 \\
            QuerySplat~\cite{li2026querysplat} & 22.69 & 0.689 & 0.464 & 21.56 & 0.669 & 0.482 & 20.99 & 0.659 & 0.495 & \textbf{3.69} \\
            LGTM~\cite{lao2026lgtm} & \underline{24.12} & \underline{0.766} & \underline{0.325} & 22.57 & \underline{0.737} & \underline{0.365} & 21.83 & \underline{0.719} & \underline{0.383} & 31.10 \\
            \rowcolor[gray]{0.95}
            \textbf{GeoSharp (rendered)} & \textbf{24.35} & \textbf{0.767} & \textbf{0.263} & \textbf{22.91} & \textbf{0.738} & \textbf{0.306} & \textbf{22.20} & \textbf{0.720} & \textbf{0.330} & 9.81 \\
            \midrule
            \multicolumn{11}{@{}l@{}}{\textit{Reference-guided refinement}} \\
            DIFIX~\cite{wu2025difix3d} & 23.75 & 0.754 & 0.237 & 22.53 & 0.725 & 0.263 & 21.92 & 0.708 & 0.277 & 2052.03 \\
            DualDiff~\cite{wang2026dualdiff3d} & 24.00 & 0.762 & \underline{0.231} & 22.79 & 0.736 & \underline{0.257} & 22.17 & 0.720 & \underline{0.271} & \underline{1497.17} \\
            GeoQuery~\cite{cao2026geoquery} & \underline{24.05} & \underline{0.765} & 0.235 & \underline{22.88} & \underline{0.739} & 0.263 & \underline{22.27} & \underline{0.723} & 0.277 & 2192.82 \\
            \rowcolor[gray]{0.95}
            \textbf{GeoSharp (refined)} & \textbf{25.57} & \textbf{0.809} & \textbf{0.203} & \textbf{24.37} & \textbf{0.781} & \textbf{0.230} & \textbf{23.86} & \textbf{0.769} & \textbf{0.241} & \textbf{350.95} \\
            \bottomrule
        \end{tabular}
    }
\end{table*}

\subsection{Training Objectives}
\label{sec:objectives}
\noindent\textbf{Gaussian Reconstruction and Rendering.}
The rendering objective consists of RGB reconstruction, depth consistency, and opacity regularization:
\begin{equation}
\mathcal L_{\mathrm{GS}}
=\uplambda_{\mathrm{rgb}}\mathcal L_{\mathrm{RGB}}
+\uplambda_{\mathrm{d}}\mathcal L_{\mathrm{depth}}
+\uplambda_{\alpha}\mathcal L_{\alpha}.
\label{eq:gs_loss}
\end{equation}
Here, $\mathcal L_{\mathrm{RGB}}$ combines pixel-wise squared error and perceptual supervision, comparing rendered images in both source and target views with their corresponding ground-truth images. $\mathcal L_{\mathrm{depth}}$ is computed only for source views and measures the squared error between Gaussian-rendered depths and the depths $\mathbf D_s$ obtained during geometry reconstruction over valid regions. $\mathcal L_{\alpha}$ regularizes accumulated opacity toward one.

\noindent\textbf{Detail Recovery.}
The refinement objective consists of RGB reconstruction and structural similarity losses:
\begin{equation}
\mathcal L_{\mathrm{refine}}
=\mathcal L_{\mathrm{RGB}}+\upeta_{\mathrm{s}}\mathcal L_{\mathrm{SSIM}}.
\label{eq:refine_loss}
\end{equation}
Here, $\mathcal L_{\mathrm{RGB}}$ supervises the refined image $\widehat{\mathbf I}_{\mathrm t}$ against its ground truth $\mathbf I_{\mathrm t}$, and $\mathcal L_{\mathrm{SSIM}}=1-\operatorname{SSIM}(\widehat{\mathbf I}_{\mathrm t},\mathbf I_{\mathrm t})$ penalizes structural differences.

\section{Experiments}

\subsection{Experimental Setting}

\noindent\textbf{Implementation Details.} GeoSharp uses pretrained VGGT-$\Omega$~\cite{wang2026vggtomega} and DINOv3~\cite{simeoni2025dinov3} as its geometry and semantic backbones. We train GeoSharp in two stages on NVIDIA PRO6000 GPUs, keeping the pretrained backbones frozen. Training images are fixed at $2048\times1152$, while the geometry backbone uses aspect-ratio-preserving low-resolution inputs with an approximate pixel budget of $512\times512$.

In the first stage, we train the feed-forward point-wise neural Gaussian network for 50K iterations on four GPUs. For each scene, we sample 2–8 source views as input and use four target views for additional supervision, with a per-GPU limit of 16 source images per iteration. In the second stage, we freeze the first-stage model and train the refiner for 50K iterations on eight GPUs with a per-GPU batch size of 8. The refiner takes initial renderings as inputs and uses two source views as references. Both stages use the AdamW optimizer with cosine learning rate decay and a maximum learning rate of \(1\times10^{-4}\).

Following prior work~\cite{jiang2025anysplat, lao2026lgtm, zhao2026structsplat}, we run the geometry backbone twice, first on the source views alone and then jointly on the source and target views. Using the camera poses of the shared source views, we align the two coordinate frames and transform the target poses into the source-only frame for rendering during training and evaluation.

\noindent\textbf{Datasets.} We train GeoSharp on the DL3DV training set and evaluate it on the DL3DV-140 benchmark~\cite{ling2024dl3dv}. To further assess zero-shot generalization, we evaluate on ScanNet++~\cite{yeshwanth2023scannetpp} and Mip-NeRF 360~\cite{barron2022mipnerf360} datasets. We use 2, 4, and 6 source views on DL3DV-140 and 6 source views on ScanNet++. The target-view sets differ across the three DL3DV-140 settings. For Mip-NeRF 360, we use three source views, following the sparse-view setting of AnySplat~\cite{jiang2025anysplat}.

\noindent\textbf{Metrics.}
We report PSNR, SSIM, and LPIPS for quantitative evaluation. Higher PSNR and SSIM and lower LPIPS indicate better reconstruction quality. Runtime is measured on an RTX 4090 GPU at $2048\times1152$ resolution.

Please refer to Appendix~\ref{apd_sec:imp} for additional implementation details.

\begin{table*}[!t]
\begin{minipage}[t]{\columnwidth}
\vspace{0pt}
    \centering
    \caption{\textbf{Quantitative comparison of novel view synthesis on the ScanNet++~\cite{yeshwanth2023scannetpp} benchmark.} Gaussian rendering and reference-guided refinement are evaluated separately, and the \textbf{best} and \underline{second-best} results are highlighted for clarity.}
    \label{tab:cmp_scannetpp}
    \resizebox{\linewidth}{!}{
        \renewcommand{\tabcolsep}{8pt}{}
        \renewcommand{\arraystretch}{1.1}
        \begin{tabular}{lccc}
            \toprule
            \textbf{Method} & PSNR $\uparrow$ & SSIM $\uparrow$ & LPIPS $\downarrow$ \\
            \midrule
            \multicolumn{4}{l}{\textit{Gaussian rendering}} \\
            AnySplat~\cite{jiang2025anysplat} & 22.49 & 0.821 & 0.369 \\
            DA3~\cite{lin2025da3} & 21.96 & 0.822 & 0.388 \\
            QuerySplat~\cite{li2026querysplat} & 23.87 & 0.841 & 0.393 \\
            LGTM~\cite{lao2026lgtm} & \underline{25.00} & \textbf{0.855} & \underline{0.304} \\
            \rowcolor[gray]{0.95}
            \textbf{GeoSharp (rendered)} & \textbf{25.09} & \underline{0.849} & \textbf{0.286} \\
            \midrule
            \multicolumn{4}{l}{\textit{Reference-guided refinement}} \\
            DIFIX~\cite{wu2025difix3d} & 24.73 & 0.842 & 0.262 \\
            DualDiff~\cite{wang2026dualdiff3d} & 24.76 & 0.845 & \underline{0.255} \\
            GeoQuery~\cite{cao2026geoquery} & \underline{25.05} & \underline{0.851} & \underline{0.255} \\
            \rowcolor[gray]{0.95}
            \textbf{GeoSharp (refined)} & \textbf{26.02} & \textbf{0.874} & \textbf{0.227} \\
            \bottomrule
        \end{tabular}
    }
\end{minipage}\hfill
\begin{minipage}[t]{\columnwidth}
\vspace{0pt}
\centering
    \caption{\textbf{Quantitative comparison of novel view synthesis on the Mip-NeRF 360~\cite{barron2022mipnerf360} benchmark.} Gaussian rendering and reference-guided refinement are evaluated separately, and the \textbf{best} and \underline{second-best} results are highlighted for clarity.}
    \label{tab:cmp_mipnerf360}
    \resizebox{\linewidth}{!}{
        \renewcommand{\tabcolsep}{8pt}{}
        \renewcommand{\arraystretch}{1.1}
        \begin{tabular}{lccc}
            \toprule
            \textbf{Method} & PSNR $\uparrow$ & SSIM $\uparrow$ & LPIPS $\downarrow$ \\
            \midrule
            \multicolumn{4}{l}{\textit{Gaussian rendering}} \\
            AnySplat~\cite{jiang2025anysplat} & 21.64 & 0.639 & 0.488 \\
            DA3~\cite{lin2025da3} & 22.67 & 0.682 & 0.473 \\
            QuerySplat~\cite{li2026querysplat} & 22.67 & 0.675 & 0.519 \\
            LGTM~\cite{lao2026lgtm} & \underline{23.97} & \textbf{0.744} & \underline{0.361} \\
            \rowcolor[gray]{0.95}
            \textbf{GeoSharp (rendered)} & \textbf{24.01} & \underline{0.735} & \textbf{0.323} \\
            \midrule
            \multicolumn{4}{l}{\textit{Reference-guided refinement}} \\
            DIFIX~\cite{wu2025difix3d} & 23.34 & 0.699 & 0.290 \\
            DualDiff~\cite{wang2026dualdiff3d} & \underline{23.72} & 0.721 & \underline{0.275} \\
            GeoQuery~\cite{cao2026geoquery} & 23.65 & \underline{0.723} & 0.287 \\
            \rowcolor[gray]{0.95}
            \textbf{GeoSharp (refined)} & \textbf{25.10} & \textbf{0.774} & \textbf{0.264} \\
            \bottomrule
        \end{tabular}
    }

\end{minipage}
\end{table*}

\begin{figure*}[!t]
    \centering
    \includegraphics[width=0.98\textwidth]{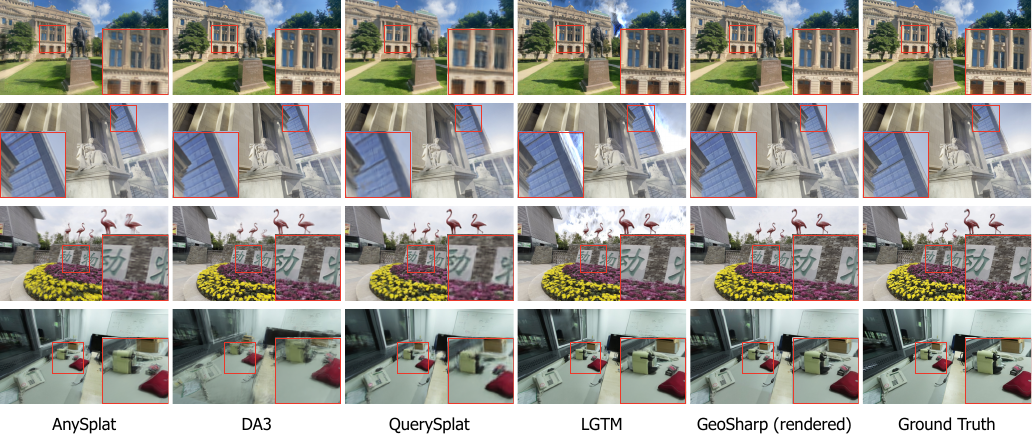}
    \caption{Qualitative comparison of Gaussian rendering results from different methods.}
    \vspace{-4mm}
    \label{fig:qualitative_gs}
\end{figure*}

\begin{figure*}[!t]
    \centering
    \captionsetup{skip=1pt}
    \includegraphics[width=0.98\textwidth]{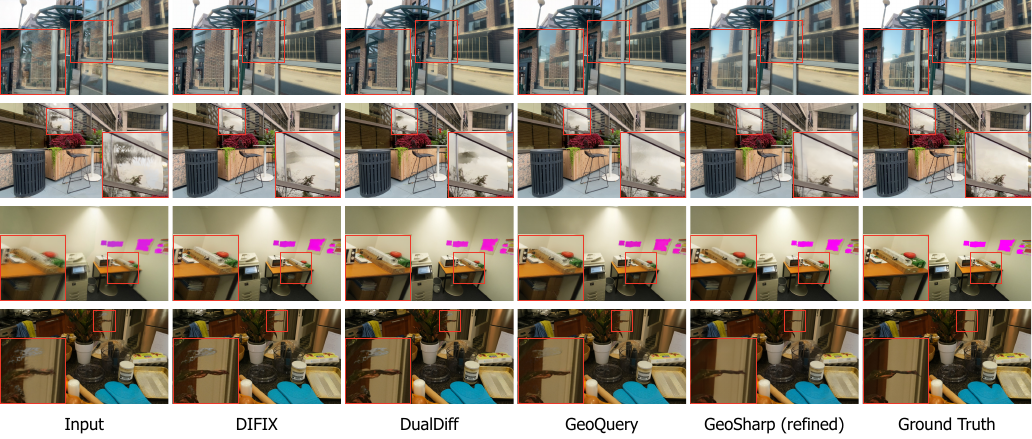}
    \caption{Qualitative comparison of different reference-guided refinement methods.}
    \label{fig:qualitative_refiner}
\end{figure*}

\subsection{Comparisons with Existing Approaches}

\noindent\textbf{Compared Baselines.}
For Gaussian rendering, we compare with AnySplat~\cite{jiang2025anysplat}, DA3~\cite{lin2025da3}, and QuerySplat~\cite{li2026querysplat}, representing voxel-wise, pixel-wise, and token-wise Gaussian prediction, respectively. Following the high-resolution re-training strategy of LGTM~\cite{lao2026lgtm}, we fine-tune their pretrained models on DL3DV with 2K rendering supervision. We also compare with LGTM, which is designed for high-resolution synthesis using textured Gaussians. As the VGGT-based multi-view implementation is not publicly available, we reproduce this variant on DL3DV using VGGT-$\Omega$ in place of VGGT for consistency with GeoSharp's geometry backbone. For reference-guided refinement, we compare with DIFIX~\cite{wu2025difix3d}, DualDiff~\cite{wang2026dualdiff3d}, and GeoQuery~\cite{cao2026geoquery}. All refiners receive the same initial renderings produced by our neural renderer.

\noindent\textbf{Gaussian Rendering.}
Table~\ref{tab:cmp_dl3dv} reports Gaussian rendering results on the DL3DV-140 benchmark with 2, 4, and 6 source views. GeoSharp achieves the highest PSNR and SSIM and the lowest LPIPS in all three settings. Compared with LGTM~\cite{lao2026lgtm}, GeoSharp improves PSNR by more than 0.2 dB and reduces LPIPS by at least 0.05. These results highlight the ability of point-wise neural Gaussian primitives to preserve fine appearance details at 2K resolution.

\noindent\textbf{Reference-Guided Refinement.}
Table~\ref{tab:cmp_dl3dv} further compares reference-guided refinement on DL3DV-140, where GeoSharp achieves the highest PSNR and SSIM and the lowest LPIPS across all source-view counts. Compared with DIFIX~\cite{wu2025difix3d}, GeoSharp improves PSNR by 1.82--1.94 dB and SSIM by 0.055--0.061, while reducing LPIPS by 12.5--14.3\%. Whereas DIFIX learns cross-view associations implicitly through full cross-view attention, GeoSharp uses geometric correspondences to localize relevant reference regions and deformable sampling to accommodate residual misalignment, enabling more targeted and source-consistent detail recovery.

\noindent\textbf{Rendering and Refinement Efficiency.}
Table~\ref{tab:cmp_dl3dv} also reports runtime at $2048\times1152$ resolution. GeoSharp renders in 9.81 ms, approximately 100 FPS, providing a $3.2\times$ speedup over LGTM~\cite{lao2026lgtm} while improving all three quality metrics. The refiner takes 350.95 ms, yielding a $4.3$--$6.2\times$ speedup over the refinement baselines, while achieving the best reconstruction quality. These results demonstrate that GeoSharp achieves real-time 2K rendering with efficient, high-quality detail recovery.

\begin{table*}[!t]
\begin{minipage}[t]{\columnwidth}
\vspace{0pt}
\centering
    \caption{Ablation study of point-wise neural Gaussian primitives on the DL3DV-140 benchmark with 2 source views. Point reliability and neural rendering are added cumulatively to the point-wise baseline, yielding the full GeoSharp renderer.}
    \label{tab:ablation_renderer}
    \resizebox{\linewidth}{!}{
        \renewcommand{\tabcolsep}{5pt}{}
        \renewcommand{\arraystretch}{1.1}
        \begin{tabular}{lccc}
            \toprule
            \textbf{Configuration} & PSNR $\uparrow$ & SSIM $\uparrow$ & LPIPS $\downarrow$ \\
            \midrule
            Pixel-wise baseline & 23.49 & 0.748 & 0.362 \\
            Point-wise baseline & 23.23 & 0.749 & 0.347 \\
            \quad + Point reliability & 23.56 & 0.755 & 0.338 \\
            \rowcolor[gray]{0.95}
            \quad + Neural rendering & 24.35 & 0.767 & 0.263 \\
            \bottomrule
        \end{tabular}
    }
\end{minipage}\hfill
\begin{minipage}[t]{\columnwidth}
\vspace{0pt}
\centering
    \caption{Ablation study of geometry-aware detail recovery on the DL3DV-140 benchmark with 2 source views. All ablated variants are trained for 25K iterations on four NVIDIA PRO6000 GPUs.}
    \label{tab:ablation_refiner}
    \resizebox{\linewidth}{!}{
        \renewcommand{\tabcolsep}{4pt}{}
        \renewcommand{\arraystretch}{1.1}
        \begin{tabular}{lccc}
            \toprule
            \textbf{Configuration} & PSNR $\uparrow$ & SSIM $\uparrow$ & LPIPS $\downarrow$ \\
            \midrule
            Global attention & 24.45 & 0.777 & 0.248 \\
            w/o CNN features & 24.82 & 0.784 & 0.232 \\
            w/o deformable sampling & 25.09 & 0.795 & 0.227 \\
            \rowcolor[gray]{0.95}
            Full model & 25.20 & 0.801 & 0.220 \\
            \bottomrule
        \end{tabular}
    }
\end{minipage}
\end{table*}

\noindent\textbf{Zero-Shot Evaluation.}
Tables~\ref{tab:cmp_scannetpp} and~\ref{tab:cmp_mipnerf360} report zero-shot novel view synthesis results on ScanNet++ and Mip-NeRF 360, respectively. Without additional training, GeoSharp achieves the highest PSNR and lowest LPIPS among Gaussian rendering methods on both datasets, while its refiner leads in all three metrics. Compared with the strongest refinement baselines, GeoSharp improves PSNR by 0.97 dB on ScanNet++ and 1.38 dB on Mip-NeRF 360. These consistent gains demonstrate the strong cross-dataset generalization of both the rendering and refinement stages.

\noindent\textbf{Qualitative Comparisons.}
Fig.~\ref{fig:qualitative_gs} compares Gaussian rendering results across outdoor and indoor scenes. GeoSharp preserves more detail in window frames and balcony structures, while rendering indoor furniture with clearer edges and more accurate shapes. Fig.~\ref{fig:qualitative_refiner} further compares refinement results obtained from the same initial renderings. The differences are particularly clear in regions with glass or mirror reflections, where the compared methods can introduce incorrect structures and visible artifacts. In contrast, GeoSharp recovers more realistic reflections and more accurate local details.

\subsection{Ablation Study}

\noindent\textbf{Ablations of Point-Wise Neural Gaussian Primitives.} We first compare a common pixel-wise Gaussian baseline~\cite{lin2025da3, zhao2026structsplat} with a basic point-wise baseline in Table~\ref{tab:ablation_renderer}. Using 3D points alone lowers PSNR from 23.49 to 23.23 dB. Incorporating point reliability then improves PSNR by 0.33 dB to 23.56 dB and reduces LPIPS to 0.338, showing that geometric reliability cues help guide primitive prediction under imperfect geometry. Adding neural rendering further increases PSNR by 0.79 dB to 24.35 dB and reduces LPIPS from 0.338 to 0.263, highlighting the benefits of encoding high-resolution appearance in neural features and decoding them with a lightweight image-space network.

\noindent\textbf{Ablations of Geometry-Aware Detail Recovery.} Table~\ref{tab:ablation_refiner} evaluates the main components of our refiner. Compared with the global-attention variant, the full model improves PSNR by 0.75 dB and reduces LPIPS by 0.028, highlighting the benefit of geometry-guided local reference aggregation. Removing CNN appearance features lowers PSNR by 0.38 dB and increases LPIPS to 0.232, showing that local texture information complements semantic features for detail recovery. Without deformable sampling, PSNR drops by 0.11 dB and LPIPS rises to 0.227, supporting its role in compensating for residual geometric misalignment. The full model achieves the best results across all three metrics.

Please refer to Appendix~\ref{apd_sec:exp_res} for further experimental results.

\section{Conclusions}

We have presented GeoSharp, a geometry-aware feed-forward framework for high-resolution novel view synthesis. By leveraging reliable coarse geometry, GeoSharp constructs point-wise neural Gaussian primitives on shared 3D points, encoding high-resolution appearance for lightweight image-space decoding. We further introduce a geometry-aware refiner that exploits Gaussian-derived correspondences and deformable feature aggregation to recover source-consistent details. Extensive experiments on three benchmarks demonstrate state-of-the-art 2K novel view synthesis, real-time rendering, and efficient detail recovery.

\clearpage
\appendix
\section*{\fontsize{15}{18}\selectfont Appendix}

\noindent
This supplementary material provides evaluation protocols, implementation details, and additional results for \textbf{GeoSharp}. The contents are organized as follows.

\noindent
Appendix~\hyperref[apd_sec:datasets]{\ref*{apd_sec:datasets}}: \textbf{Datasets}

\noindent
Appendix~\hyperref[apd_sec:imp]{\ref*{apd_sec:imp}}: \textbf{Implementation Details}
\begin{itemize}[leftmargin=1.5em,nosep,topsep=3pt]
    \item Point-Wise Neural Gaussian Primitives
    \item Geometry-Aware Detail Recovery
    \item Training Objectives
    \item Baseline Configurations
\end{itemize}

\noindent
Appendix~\hyperref[apd_sec:exp_res]{\ref*{apd_sec:exp_res}}: \textbf{Additional Experimental Results}
\begin{itemize}[leftmargin=1.5em,nosep,topsep=3pt]
    \item Ablation of Point-Wise Neural Gaussians
    \item Refinement Across Gaussian Methods
    \item Multi-View Consistency of Refiners
    \item Qualitative Comparisons
\end{itemize}

\vspace{0.5em}

\section{Datasets}
\label{apd_sec:datasets}

\noindent\textbf{DL3DV.}
We evaluate on DL3DV-140~\cite{ling2024dl3dv} under three sparse-view settings with 2, 4, and 6 source views. These settings use temporal windows of 10, 30, and 50 frames and contain 4, 6, and 8 target views, respectively. The source and target view sets are fixed across methods within each setting. All images are evaluated at $2048\times1152$ resolution.

\noindent\textbf{ScanNet++.}
We evaluate on 50 validation scenes from ScanNet++~\cite{yeshwanth2023scannetpp}, with six source views and eight target views per scene. We use the undistorted DSLR images. The evaluation resolution is $1744\times1168$.

\noindent\textbf{Mip-NeRF 360.}
We evaluate on Mip-NeRF 360~\cite{barron2022mipnerf360} using the split adopted by AnySplat~\cite{jiang2025anysplat}. Each scene uses three source views. The evaluation resolution is $2048\times1152$.

\section{Implementation Details}
\label{apd_sec:imp}

\subsection{Point-Wise Neural Gaussian Primitives}

\noindent\textbf{Backbones and Point Selection.}
We use pretrained VGGT-$\Omega$-1B~\cite{wang2026vggtomega} and DINOv3 ViT-L/16~\cite{simeoni2025dinov3} to extract geometry and semantic features, respectively. Both backbones remain frozen during training. For source images at $2048\times1152$, the backbone input resolution is $688\times384$ (width $\times$ height). Representative points are selected using a voxel grid with a cell size of 0.001.

\noindent\textbf{Reliability Estimation.}
For each point $\mathbf p_j$ projected into source view $i\ne s(j)$, we compare its projected depth $z_{ij}$ with the depth $d_{ij}$ sampled from that view's depth map. The depth tolerance is
\begin{equation}
\tau_{ij}=0.01+0.02\max(|d_{ij}|,|z_{ij}|).
\end{equation}
We first discard projections outside the image or with nonpositive depth. We also exclude occluded observations satisfying $d_{ij}<z_{ij}-\tau_{ij}$. Among the remaining observations, a depth difference satisfying $|d_{ij}-z_{ij}|\leq\tau_{ij}$ counts as support; otherwise, it counts as conflict. We combine these counts with source depth confidence $\kappa_j$ to compute the reliability feature $\mathbf r_j$ defined in the manuscript.

\begin{table}[t]
    \centering
    \caption{\textbf{Ablations of the neural Gaussian renderer} on DL3DV-140 with two source views. Configurations without point-wise prediction use pixel-wise Gaussians.}
    \label{tab:supp-additional-ablations}
    \footnotesize
    \renewcommand{\arraystretch}{1.15}
    \setlength{\tabcolsep}{3pt}
    \resizebox{\linewidth}{!}{
    \begin{tabular}{ccccccc}
        \toprule
        \textbf{Setting} & \shortstack{Point-wise\\Prediction} & \shortstack{Point\\Reliability} & \shortstack{Neural\\Rendering} & PSNR $\uparrow$ & SSIM $\uparrow$ & LPIPS $\downarrow$ \\
        \midrule
        (a) & \xmark & \xmark & \xmark & 23.49 & 0.748 & 0.362 \\
        \midrule
        (b) & \cmark & \xmark & \xmark & 23.23 & 0.749 & 0.347 \\
        (c) & \xmark & \xmark & \cmark & 24.09 & 0.761 & 0.300 \\
        \midrule
        (d) & \cmark & \cmark & \xmark & 23.56 & 0.755 & 0.338 \\
        (e) & \cmark & \xmark & \cmark & 24.20 & 0.766 & 0.268 \\
        \midrule
        \rowcolor[gray]{0.95}
        \textbf{(f)} & \cmark & \cmark & \cmark & \textbf{24.35} & \textbf{0.767} & \textbf{0.263} \\
        \bottomrule
    \end{tabular}
    }
\end{table}

\begin{table*}[!t]
    \centering
    \caption{\textbf{Robustness of refiners to initial renderings from different Gaussian models} on DL3DV-140 with two source views. The \textbf{best} and \underline{second-best} results are highlighted.}
    \label{tab:supp-cross-gs}
    \footnotesize
    \resizebox{\textwidth}{!}{
        \setlength{\tabcolsep}{4pt}
        \renewcommand{\arraystretch}{1.1}
        \begin{tabular}{l*{4}{ccc}}
            \toprule
            \multirow{2}{*}{\textbf{Method}} & \multicolumn{3}{c}{\textbf{AnySplat}} & \multicolumn{3}{c}{\textbf{DA3}} & \multicolumn{3}{c}{\textbf{QuerySplat}} & \multicolumn{3}{c}{\textbf{LGTM}} \\
            \cmidrule(lr){2-4}\cmidrule(lr){5-7}\cmidrule(lr){8-10}\cmidrule(lr){11-13}
            & PSNR $\uparrow$ & SSIM $\uparrow$ & LPIPS $\downarrow$ & PSNR $\uparrow$ & SSIM $\uparrow$ & LPIPS $\downarrow$ & PSNR $\uparrow$ & SSIM $\uparrow$ & LPIPS $\downarrow$ & PSNR $\uparrow$ & SSIM $\uparrow$ & LPIPS $\downarrow$ \\
            \midrule
            Initial rendering & \underline{21.43} & \underline{0.662} & 0.441 & 23.58 & 0.746 & 0.387 & \underline{22.69} & 0.689 & 0.464 & \underline{24.12} & \underline{0.766} & 0.325 \\
            DIFIX~\cite{wu2025difix3d} & 20.09 & 0.630 & \underline{0.327} & 22.77 & 0.726 & \underline{0.272} & 21.12 & 0.656 & \underline{0.317} & 23.33 & 0.749 & 0.245 \\
            DualDiff~\cite{wang2026dualdiff3d} & 20.67 & 0.657 & 0.329 & \underline{23.59} & \underline{0.754} & 0.278 & 22.06 & \underline{0.692} & 0.335 & 23.84 & \underline{0.766} & \underline{0.239} \\
            GeoQuery~\cite{cao2026geoquery} & 20.48 & 0.651 & 0.345 & 23.39 & 0.749 & 0.291 & 21.84 & 0.687 & 0.344 & 23.76 & 0.765 & 0.252 \\
            \midrule
            \textbf{GeoSharp (refined)} & \textbf{21.98} & \textbf{0.696} & \textbf{0.286} & \textbf{24.85} & \textbf{0.793} & \textbf{0.226} & \textbf{23.40} & \textbf{0.736} & \textbf{0.263} & \textbf{25.31} & \textbf{0.803} & \textbf{0.210} \\
            \bottomrule
        \end{tabular}
    }
\end{table*}

\noindent\textbf{Gaussian Prediction.}
We project geometry and semantic features to 192 channels each. A texture CNN extracts 96-channel appearance features from the source images. For each selected point, we sample the three feature types at its associated source pixel. An MLP fuses the sampled features with $\mathbf r_j$ to produce a 192-channel point representation. These point features are mean-pooled into voxels of size 0.005, where two sparse 3D convolutions aggregate local context. We map the resulting updates back to the points and add them to the original point features. A Gaussian head then decodes the updated features into Gaussian attributes.

\noindent\textbf{Neural Appearance Encoding.}
For each Gaussian, we sample source RGB and CNN appearance features on the $4\times4$ grid. Invalid projections use the values at the associated source pixel, and their validity mask is set to zero. The patch encoder $\upphi$ first projects $\mathbf h_j$ to 32 channels and broadcasts the projected feature over the grid. It then concatenates this feature with the sampled RGB, CNN appearance features, and validity mask $\mathbf V_j$. A 32-channel $3\times3$ convolution followed by GELU processes the concatenated patch. The output is flattened and passed through a linear layer to produce the 16-dimensional appearance feature $\mathbf e_j$.

\noindent\textbf{Neural Rendering.}
The decoder $\uppsi$ receives the rasterized RGB map, neural appearance feature map, and accumulated opacity map. It uses two $3\times3$ convolutions with 32 hidden channels to predict an RGB residual. This residual is added to the rasterized RGB to obtain the neural rendering.

\begin{table}[!t]
    \centering
    \caption{\textbf{Multi-view consistency of refiners} on DL3DV-140 with two source views.}
    \label{tab:supp-consistency}
    \small
    \setlength{\tabcolsep}{6pt}
    \renewcommand{\arraystretch}{1.1}
    \begin{tabular}{lc}
        \toprule
        \textbf{Method} & MEt3R $\downarrow$ \\
        \midrule
        Initial rendering & \underline{0.06500} \\
        DIFIX & 0.06651 \\
        DualDiff & 0.06508 \\
        GeoQuery & 0.06671 \\
        \midrule
        \textbf{GeoSharp (refined)} & \textbf{0.06239} \\
        \bottomrule
    \end{tabular}
\end{table}

\subsection{Geometry-Aware Detail Recovery}

We use DINOv3 ViT-B/16~\cite{simeoni2025dinov3} to extract semantic features from the rendered and reference images at their original resolution. A texture CNN extracts 128-channel appearance features from the same images. We fuse the two feature streams through channel projection and channel-wise gating. The fused features form 768-channel image tokens on a $1/16$-resolution grid. Deformable aggregation gathers reference features using 12 heads with four samples per head. The aggregated features are computed once and reused across six transformer blocks. The RGB decoder processes the updated target tokens through three convolutional upsampling stages with 384, 192, and 96 channels, respectively, and outputs the refined RGB image.

\subsection{Training Objectives}

To balance reconstruction quality and memory usage, we compute the LPIPS loss on full images at $1/4$ resolution and on $256\times256$ patches cropped at the original resolution. For target views, the rendering loss is computed only at pixels with accumulated opacity above 0.05.

\subsection{Baseline Configurations}

\noindent\textbf{Gaussian Rendering.}
We fine-tune pretrained AnySplat~\cite{jiang2025anysplat}, DA3~\cite{lin2025da3}, and QuerySplat~\cite{li2026querysplat} on DL3DV for 50K iterations with 2K supervision. For LGTM~\cite{lao2026lgtm}, we use VGGT-$\Omega$ as the geometry backbone. Training consists of two phases: 25K iterations of 2D Gaussian prediction, followed by another 25K iterations of textured Gaussian prediction. For all models, source and target views are sampled using the same strategy as GeoSharp.

\noindent\textbf{Reference-Guided Refinement.}
We evaluate DIFIX~\cite{wu2025difix3d}, DualDiff~\cite{wang2026dualdiff3d}, and GeoQuery~\cite{cao2026geoquery} using their released pretrained weights. All refiners, including GeoSharp, receive the same initial renderings. GeoQuery additionally receives source-view Z-depth.

\section{Additional Experimental Results}
\label{apd_sec:exp_res}

\begin{figure*}[!t]
    \centering
    \captionsetup{skip=2pt} \includegraphics[width=0.95\linewidth,height=0.85\textheight,keepaspectratio]{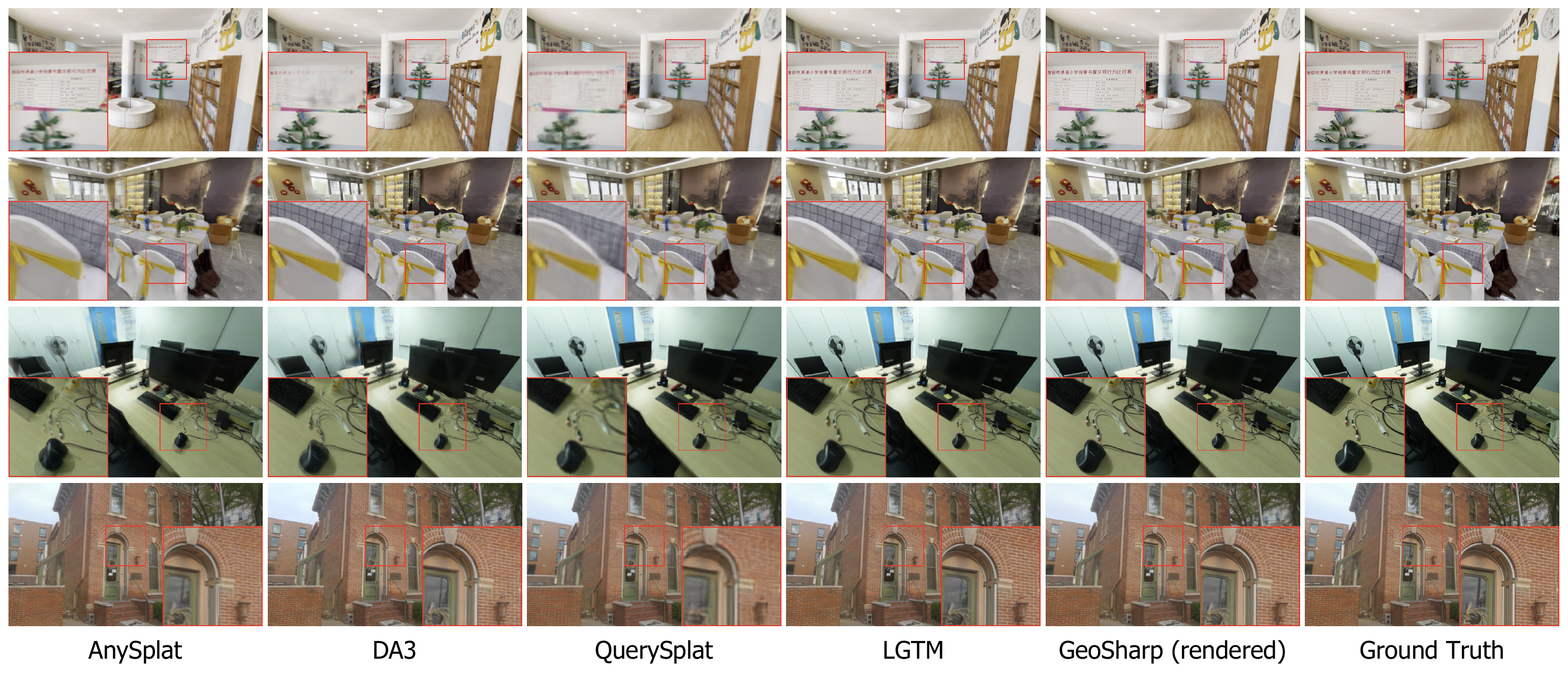}
    \caption{Additional visualizations of Gaussian rendering results.}
    \label{fig:supp-gs-four}
\end{figure*}

\begin{figure*}[!t]
    \centering
    \captionsetup{skip=2pt} \includegraphics[width=0.95\linewidth,height=0.85\textheight,keepaspectratio]{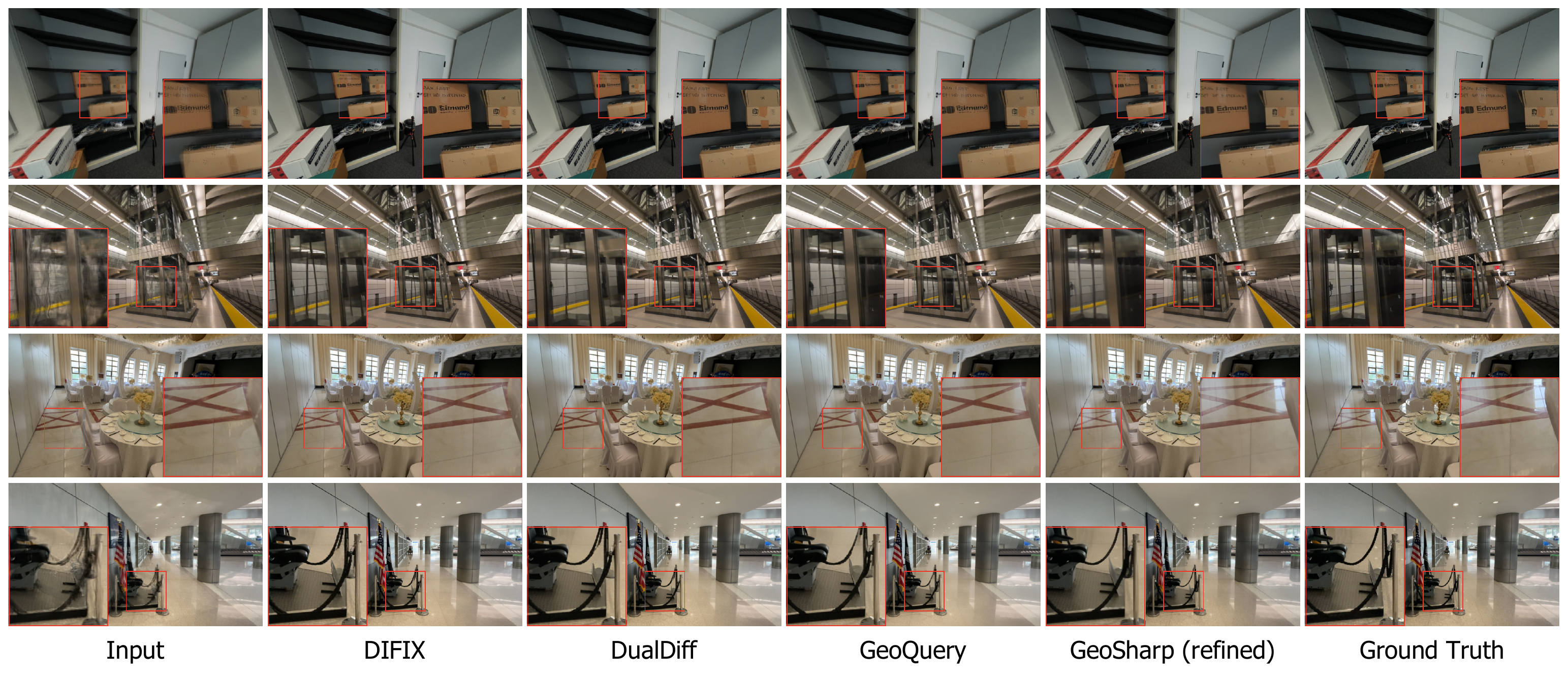}
    \caption{Additional visualizations of reference-guided refinement results.}
    \label{fig:supp-refiner-four}
\end{figure*}

\subsection{Ablation of Point-Wise Neural Gaussians}

We provide a detailed ablation of point-wise neural Gaussian primitives in Table~\ref{tab:supp-additional-ablations}. All configurations are trained for 50K iterations under identical settings and evaluated on DL3DV-140 with two source views.

\noindent\textbf{Point-Wise Prediction.}
Relative to the pixel-wise baseline (a), the basic point-wise model (b) reduces LPIPS by 0.015 but lowers PSNR by 0.26~dB. Thus, point-wise prediction alone does not improve all quality metrics. With neural rendering enabled and reliability disabled, we compare the pixel-wise model (c) with the point-wise model (e). The point-wise model improves PSNR by 0.11~dB and SSIM by 0.005, while reducing LPIPS by 0.032. These consistent gains suggest that the shared point representation is more effective when combined with neural appearance decoding.

\noindent\textbf{Point Reliability.}
Adding reliability to the point-wise baseline, from (b) to (d), increases PSNR by 0.33~dB and reduces LPIPS from 0.347 to 0.338. It also brings PSNR above the pixel-wise baseline (a). The improvement persists with neural rendering: from (e) to (f), reliability increases PSNR by 0.15~dB and reduces LPIPS from 0.268 to 0.263. The gains in both settings support using geometric reliability to guide Gaussian prediction alongside learned appearance decoding.

\noindent\textbf{Neural Rendering.}
We assess neural rendering for the pixel-wise baseline, from (a) to (c), the basic point-wise model, from (b) to (e), and the reliability-aware point-wise model, from (d) to (f). The corresponding PSNR gains are 0.60~dB, 0.97~dB, and 0.79~dB, with LPIPS reductions of 0.062, 0.079, and 0.075. The improvements across all three configurations show that neural appearance features and image-space decoding benefit both pixel accuracy and perceptual quality.

\subsection{Refinement Across Gaussian Methods}

We evaluate the robustness of refiners to initial renderings produced by different Gaussian reconstruction models. On DL3DV-140 with two source views, we apply different refiners to renderings from AnySplat~\cite{jiang2025anysplat}, DA3~\cite{lin2025da3}, QuerySplat~\cite{li2026querysplat}, and LGTM~\cite{lao2026lgtm}, without additional training or fine-tuning. Table~\ref{tab:supp-cross-gs} shows that GeoSharp achieves the best PSNR, SSIM, and LPIPS for all four Gaussian inputs. This consistent advantage indicates that GeoSharp has the strongest generalization to initial renderings from different Gaussian models.

\subsection{Multi-View Consistency of Refiners}

We use MEt3R~\cite{asim2025met3r} to evaluate the multi-view consistency of images produced by different refiners. Evaluation is conducted on DL3DV-140 with two source views. For each scene, we form three adjacent pairs from the four target views. Each pair is evaluated in both directions at $512\times288$. As shown in Table~\ref{tab:supp-consistency}, GeoSharp achieves the lowest MEt3R of 0.06239, a 4.02\% reduction from the initial renderings (0.06500). GeoSharp produces the most consistent refined outputs among the compared methods.

\subsection{Qualitative Comparisons}

We provide additional visualizations of Gaussian rendering and refinement in Figs.~\ref{fig:supp-gs-four} and~\ref{fig:supp-refiner-four}, respectively.

\clearpage

{
    \small
    \bibliographystyle{ieeenat_fullname}
    \bibliography{main}
}

\end{document}